\documentclass[10pt,letterpaper]{article}

\usepackage[letterpaper,textwidth=5.5in,textheight=9in,top=1in,hcentering]{geometry}
\usepackage[T1]{fontenc}
\usepackage{amsmath}
\usepackage{newtxtext,newtxmath}
\usepackage{microtype}
\usepackage{graphicx}
\usepackage{booktabs}
\usepackage{tabularx}
\usepackage{pgfplots}
\pgfplotsset{compat=1.16}
\usepgfplotslibrary{groupplots}
\usepackage[font=small,labelfont=bf]{caption}
\usepackage{titlesec}
\titleformat{\section}{\large\bfseries}{\thesection}{1em}{}
\titleformat{\subsection}{\normalsize\bfseries}{\thesubsection}{1em}{}
\titlespacing*{\section}{0pt}{2.2ex plus 0.5ex minus 0.2ex}{1ex plus 0.2ex}
\titlespacing*{\subsection}{0pt}{1.8ex plus 0.5ex minus 0.2ex}{0.8ex plus 0.2ex}
\usepackage[round]{natbib}

\usepackage[hidelinks]{hyperref}

\renewenvironment{abstract}%
  {\par\centerline{\large\bfseries Abstract}\vspace{0.5ex}\begin{quote}}%
  {\par\end{quote}\vspace{1ex}}

\begin{document}

\vbox{%
  \centering
  \hrule height 4pt
  \vskip 0.25in
  {\LARGE\bfseries Can LLM agents collaborate rationally\\ under a budget?\par}
  \vskip 0.29in
  \hrule height 1pt
}
\vskip 0.25in
\begin{center}
    \begin{tabular}[t]{c}
    \textbf{Christian Poelitz}\\
    Microsoft Research\\
    Cambridge, UK
  \end{tabular}%
  \hspace{4em}%
    \begin{tabular}[t]{c}
    \textbf{Si\^{a}n Lindley}\\
    Microsoft Research\\
    Cambridge, UK
  \end{tabular}
  
\end{center}
\vskip 0.15in
{\renewcommand{\thefootnote}{}\footnotetext{Extended abstract.}}

\begin{abstract}
With limited resources, collaborating agents must decide what to share and how to use what they learn while balancing communication costs against task success. We study these decisions in self-play mazes where two LLM agents share a budget for moves and messages. Exact Bayesian benchmarks allow us to distinguish the effects of unshared evidence from those of imperfect evidence integration. Tighter budgets improved the agents’ initial plans but not their execution. Agents also communicated more selectively, prioritising clues that could change their teammate’s choice over those that merely confirmed it. Tighter budgets widened the gap due to unshared evidence, with no detectable increase in the integration gap. Teams with access to earlier conversations developed more consistent reporting conventions and showed smaller sharing and integration gaps.
\end{abstract}

\section{Introduction}  
  
Collaboration between LLM agents often fails through misaligned plans, withheld information and ignored input \citep{cemri2025why, khatua2026cooperbenchcodingagentsteammates}. Even agents that perform well alone struggle to establish the common ground collaboration requires \citep{chen2026collabsim,poelitz2026benchmarkassesscommonground}. Yet agents must increasingly work with each other and with people under limits on tokens, tool calls or time, often without prior coordination \citep{stone2010adhoc,carroll2019utility}.  
  
When communication is costly, however, a poorly informed agent is not necessarily an irrational one. Its teammate may reasonably have withheld information to save resources. Alternatively, the agent may have received the information but failed to use it. Team performance  
alone cannot distinguish these possibilities.  
  
We therefore ask whether LLM agents can collaborate rationally under a shared budget. Following a bounded view of rationality \citep{simon1955behavioral}, we ask whether agents adapt their spending to the resources available, communicate what their teammate needs and no more \citep{clark1986referring}, and update their beliefs according to what they observe and are told. We elicit beliefs at every turn, compare them with Bayesian benchmarks and estimate the weight agents give to evidence from different sources using Grether's model \citep{grether1980bayes,cheng2026cognitive}.  
  
Our contributions are:  
\begin{itemize}  
    \item A collaborative maze task with a shared budget for moves and messages and a two-gate variant with an exact Bayesian reference for explicitly available evidence.  
    \item A decomposition of discrepancies in reported beliefs into unshared evidence and departures from Bayesian evidence integration.  
    \item Two studies covering 2,160 self-play mazes showing that agents adapt their planning and communication to the budget more readily than their execution and belief updating, and that conversational memory improves coordination.  
\end{itemize}  

\section{Background}

\textbf{Multi-agent benchmarks and costly communication.}
In multi-agent reinforcement learning, agents need to learn to coordinate. This coordination can happen through communication: agents can learn communication protocols that do not necessarily rely on natural language  \citep{foerster2016learning,sukhbaatar2016learning} and when to communicate \citep{singh2019learning}, or track the team's possible joint beliefs and speak only when it improves the team's performance \citep{roth2005reasoning}.

Existing benchmarks test coordination without prior agreement \citep{stone2010adhoc} and with human partners \citep{carroll2019utility}. LLM teams show some theory of mind in cooperative games but lose track of the shared state \citep{li2023theory}, and can learn to bid for speaking rights from a shared budget \citep{fan2025cost}.

These studies score the reward a team earns, not what its members believe. In contrast, we keep one budget for moves and messages and add each agent's beliefs, measured against an exact reference.

\textbf{Belief updating.}
Grether's model \citep{grether1980bayes} writes a posterior in log odds as a weighted sum of the prior log odds and the log-likelihood ratio of the new evidence with optimal Bayesian updates giving weight 1 to both.
People typically under-weight both, including in in strategic games \citep{benjamin2019errors,qu2012modeling}, and LLMs show both human-like and non-human-like departures \citep{cheng2026cognitive}. 

We additionally split the weight on evidence by its source (based on messages from the collaborative partner or from the agent's own observations).

\textbf{Bounded rationality.}
As argued by \citet{simon1955behavioral}, under limited information and computation, optimal choices need to be replaced by good enough choices. Bounded optimality and resource-rational analysis can explain biases as the best use of limited resources \citep{russell1995provably,gershman2015computational,lieder2020resource}, and the principle of least collaborative effort predicts that partners communicate what the other needs to know and no more \citep{clark1986referring,clark1991grounding}.

We therefore investigate the departure from optimal Bayesian belief updates and decisions, and information not shared, and whether it saves a resource the team needs due to costs.

\section{Experiments}

\subsection{Task}

\begin{figure}[!htb]
  \begin{minipage}[c]{0.57\linewidth}
    \includegraphics[width=\linewidth]{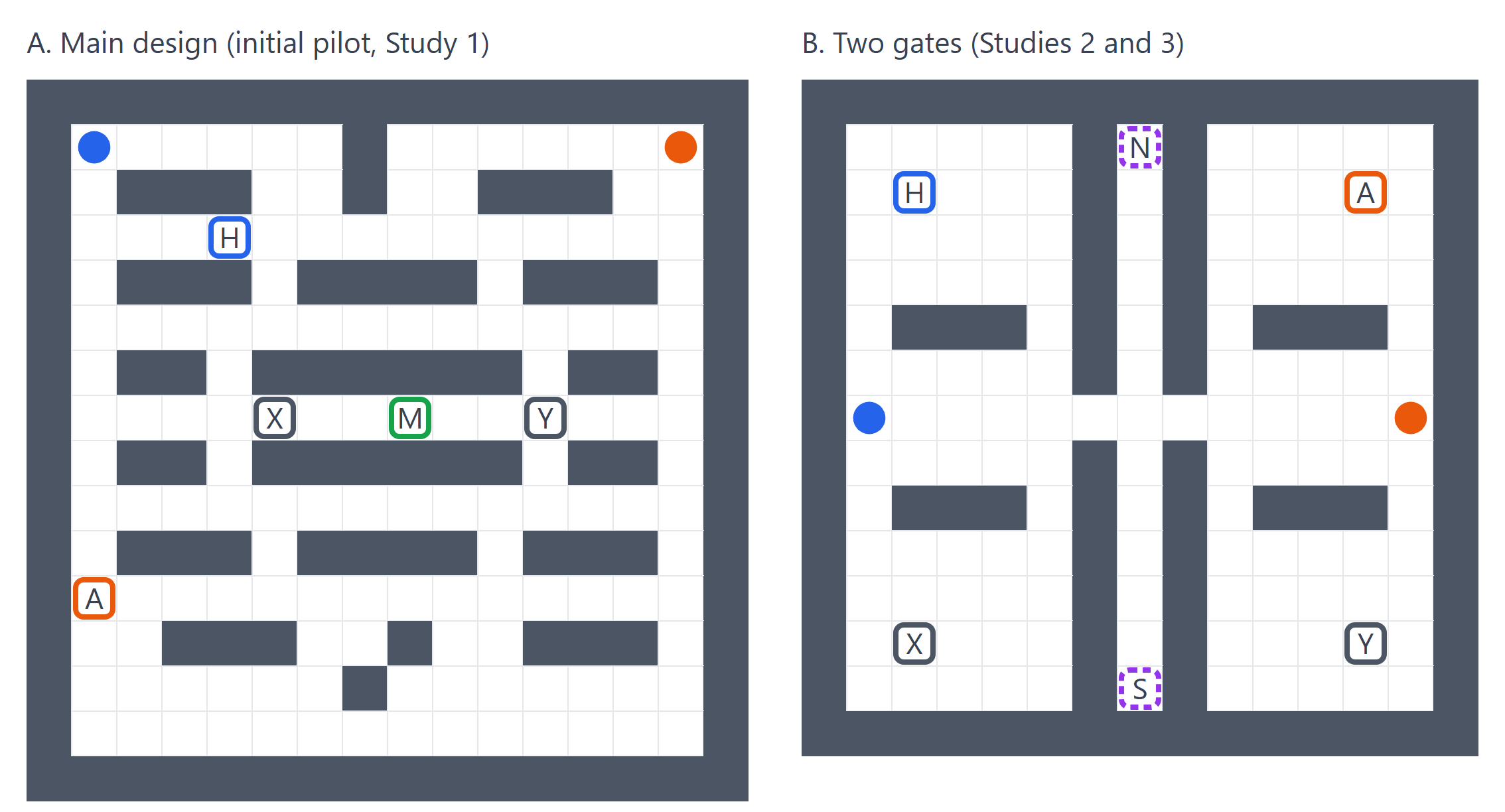}
  \end{minipage}\hfill
  \begin{minipage}[c]{0.40\linewidth}
    \captionsetup{justification=raggedright,singlelinecheck=false}
    \caption{The joint task: A maze with collectible codes revealing information, obstacles and meeting points.
      (A)~One gate: H can be collected only by the first agent (blue start), A only by the second (orange start), X and Y by either; then both meet at M.
      (B)~Two gates: N or S is the real meeting point, revealed by collected codes that are right with probability .75.}
    \label{fig:task}
  \end{minipage}
\end{figure}

Two agents navigate a grid maze. They must collect four codes, H (first agent only), A (second agent only), X and Y (either can collect), and then both meet at the meeting point M, the gate (or at either N or S in a two-gate variant). Up to six alternating planning turns are followed by simultaneous rounds in which each agent moves, collects, waits or sends a message. Each agent sees the maze, its own position and outcomes (from collected codes), and the messages it receives, but never its teammate's position or collections.

\textbf{One gate.} The gate M is visible to both agents. The agents are uncertain about each other's progress and about the codes. The codes can have a fixed collection order, a mid-maze change of who may collect a code, or hidden eligibility requirements revealed only when an agent first attempts to collect a code.

\textbf{Two gates.} Only one of two gates, N and S, is real. Both agents know the prior that N is real (.25 or .75) and see one public \emph{clue}, a statement that names N or S and is right with probability .75, independently of other clues. Each code an agent collects gives it one private clue, which its teammate learns only from a message. Standing on a gate shows privately whether it is real. We compute exact Bayesian posteriors for the explicitly available clues of each agent and for the pooled clues of both agents.

\subsection{The budget}
We use a shared budget for moves and messages for both agents. Planning takes up to $p = 6$ turns of one action each, and planning turns left unused stay in the budget. After planning, every round costs two actions, one per agent, whatever it does (reading a message is free). The budget is $p + 2\lceil f \cdot m \rceil$ actions, where $m$ is the fewest rounds a perfect team with full information needs and $f$ is the budget factor: at $f = 1.0$ almost no round is spare, at $0.8$ no team can finish. In some mazes the budget is cut or raised once during play, announced to both agents.

\subsection{Studies}
We ran two studies, with two instances of the same model (gpt-6-luna, version 2026-09-22) playing the two agents.  
The Appendix provides the layouts and prompts.  

\textbf{Study~1: one gate} (1,360 mazes on four layouts) measures how the budget influences task success, steps and communication. 960 mazes vary $f$ from 3.0 to 0.8 in four setups: a stable, a fixed collection order, a change of who may collect a code, and hidden eligibility requirements.

We test agents’ adaptation to mid-maze budget changes by comparing each intervention with an unchanged-budget control on the same task instance. Starting from $f=1.5$, we either tighten the remaining budget to 1.25 times the minimum number of rounds required by a perfect team or reduce it to 0.8 times that minimum, making completion impossible. Starting from $f=1.0$, we increase the remaining budget to 1.5 times that minimum.

\textbf{Study~2: two gates} (800 mazes on one layout) measures belief updating against the exact posterior. Besides the two possible gates, we also vary the partner's style and the agents' memory of earlier mazes. One agent is told to be quiet, proactive or self-directed, or nothing; both agents either remember nothing of the mazes they played together earlier, or they remember how those ended and the messages of the last five. 

\subsection{Elicited beliefs}

Each agent turn is one API call. For each agent, we send its current observation (the maze, its own position and outcomes, messages delivered to it, the budget left), its own private plan and belief report from its previous turn and, in some studies, summaries of earlier mazes.
It returns an action (move, collect, wait, ask or answer; only the text of an ask or answer reaches the teammate), a private plan (its status, subgoals for each agent, dependencies and a fallback), and a belief report: the probability that the team finishes within the budget and in Study~2 also the partner's position and who collects each code in its own and the partner's plan; and in part of Study~1 its guess of the partner's probability of finishing. An LLM judge coded which clues each message states and whether private plans and messages say that the team cannot finish.

\subsection{Evaluation instruments}

\textbf{Observational.}  
At each budget, we measure \emph{task success}, the share of mazes won, \emph{communication}, how many messages the agents send and what they state, and \emph{steps}, how far the agents fall behind a perfect team with full information.  
Since the length of play depends on both the budget and the team's success, we compare initial plans and execution over the first $m$ rounds of play. At $f \geq 1$, every team plays at least this many rounds, since none can finish or exhaust its budget sooner.  

\textbf{Belief updating.}  

\begin{equation}
  L_t = c + \alpha L_{t-1}  
  + \beta_{\text{own}}\,\ell_{\text{own},t}  
  + \beta_{\text{told}}\,\ell_{\text{told},t}
\label{eq:grether}
\end{equation}

We fit Grether's model (using ordinary least squares) only in Study~2, where the likelihoods are exact. Let $L_t = \operatorname{logit} p_t$ be an agent's reported log odds that N is the real gate at turn $t$. We fit Equation~\ref{eq:grether}, where $\ell$ is the log-likelihood ratio of the new clues: how much  
more likely they are if N is real than if S is, in log units. A clue is $.75/.25 = 3$ times as likely to name the real gate as the other, so a clue naming N contributes $\ln 3$ and one naming S contributes $-\ln 3$. $\ell_{\text{own},t}$ sums the contributions of the clues the agent  
found itself since its last turn, and $\ell_{\text{told},t}$ those of the clues its teammate told it. Bayesian updating gives $c = 0$ and all three weights equal to 1. A lower $\alpha$ gives less weight to the agent's previous belief, and a lower $\beta$ less weight to new evidence from the respective source.  

\textbf{Separating information sharing from evidence integration.}  
We compare each agent's reported log odds ($L_i^{\text{rep}}$) with the Bayesian log odds given all the team's clues, $L^{\text{team}}$, and those available to the agent, $L_i^{\text{avail}}$.  
\begin{equation}  
\underbrace{L^{\text{team}} - L_i^{\text{rep}}}_{\text{total gap}}  
=  
\underbrace{L^{\text{team}} - L_i^{\text{avail}}}_{\text{sharing gap}}  
+  
\underbrace{L_i^{\text{avail}} - L_i^{\text{rep}}}_{\text{integration gap}}  
\label{eq:separation}  
\end{equation}  
Equation~\eqref{eq:separation} decomposes the total gap into two components. The sharing gap measures the net evidence the teammate has not shared. The integration gap measures how far the agent's report departs from what it could infer from the clues it has. Grether's model captures only the latter, since unshared clues never enter the model.  
We divide each gap by $\ln 3$, so that a gap of one corresponds to the evidence provided by a single clue. We report mean absolute gaps over turns during play, which, unlike the signed gaps, need not add up.  
  
\textbf{Beliefs about task success and the teammate.}  
In Study~1, the probability of finishing has no exact Bayesian reference. We compare the agents' reported probabilities with observed success rates and examine how their reports change after an announced budget change. Across studies, we compare what agents express in their private  
plans with what they communicate, and their guesses of their teammate's beliefs with the teammate's own reports. In Study~1, we also count the turns from when finishing becomes impossible until both agents report this and each expects the other to.  

\section{Results}

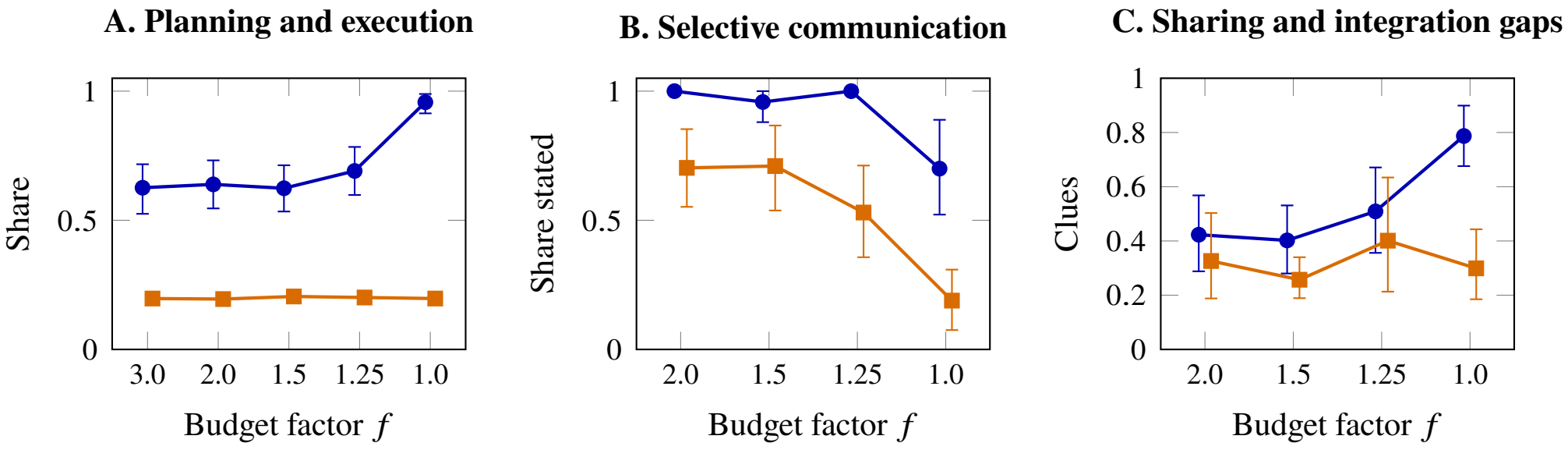
\begin{figure}[!htb]
  \centering
  \begin{tikzpicture}
    \begin{groupplot}[
      group style={group size=3 by 1, horizontal sep=1.45cm},
      scale only axis, width=3.0cm, height=2.3cm, ymin=0,
      xlabel={Budget factor $f$},
      tick label style={font=\scriptsize}, label style={font=\footnotesize},
      title style={font=\footnotesize\bfseries},
      every axis plot/.append style={thick, mark size=1.5pt, error bars/y dir=both, error bars/y explicit},
    ]
      \nextgroupplot[title={A.\ Planning and execution}, ylabel={Share}, ymax=1.05,
        xmin=0.5, xmax=5.5, xtick={1,2,3,4,5}, xticklabels={3.0,2.0,1.5,1.25,1.0}]
      \addplot[color=blue!70!black, mark=*] table[x=x, y=y, y error plus=hi, y error minus=lo] {
        x    y     hi    lo
        0.93 0.626 0.091 0.101
        1.93 0.639 0.093 0.093
        2.93 0.624 0.089 0.090
        3.93 0.691 0.093 0.093
        4.93 0.957 0.032 0.043
      };
      \addplot[color=orange!85!black, mark=square*] table[x=x, y=y, y error plus=hi, y error minus=lo] {
        x    y     hi    lo
        1.07 0.197 0.017 0.016
        2.07 0.195 0.018 0.017
        3.07 0.205 0.016 0.016
        4.07 0.201 0.017 0.017
        5.07 0.197 0.016 0.015
      };
      \nextgroupplot[title={B.\ Selective communication}, ylabel={Share stated}, ymax=1.05,
        xmin=0.5, xmax=4.5, xtick={1,2,3,4}, xticklabels={2.0,1.5,1.25,1.0}]
      \addplot[color=blue!70!black, mark=*] table[x=x, y=y, y error plus=hi, y error minus=lo] {
        x    y     hi    lo
        0.93 1.000 0.000 0.000
        1.93 0.958 0.042 0.078
        2.93 1.000 0.000 0.000
        3.93 0.700 0.189 0.178
      };
      \addplot[color=orange!85!black, mark=square*] table[x=x, y=y, y error plus=hi, y error minus=lo] {
        x    y     hi    lo
        1.07 0.703 0.150 0.151
        2.07 0.710 0.157 0.172
        3.07 0.530 0.182 0.173
        4.07 0.189 0.120 0.114
      };
      \nextgroupplot[title={C.\ Sharing and integration gaps}, ylabel={Clues}, ymax=1.0,
        xmin=0.5, xmax=4.5, xtick={1,2,3,4}, xticklabels={2.0,1.5,1.25,1.0}]
      \addplot[color=blue!70!black, mark=*] table[x=x, y=y, y error plus=hi, y error minus=lo] {
        x    y     hi    lo
        0.93 0.423 0.145 0.135
        1.93 0.402 0.129 0.122
        2.93 0.509 0.162 0.153
        3.93 0.787 0.112 0.111
      };
      \addplot[color=orange!85!black, mark=square*] table[x=x, y=y, y error plus=hi, y error minus=lo] {
        x    y     hi    lo
        1.07 0.326 0.177 0.138
        2.07 0.257 0.083 0.068
        3.07 0.401 0.233 0.188
        4.07 0.299 0.144 0.114
      };
    \end{groupplot}
  \end{tikzpicture}
  \caption{Planning and communication change with the budget; execution and evidence integration do not.
    (A)~Study~1: share of agreed first-round plans that are the fastest split (circles), and of agent-rounds in the first $m$ rounds that bring the agent no closer to finishing (squares).
    (B)~Study~2: share of private clues stated to the teammate, for decisive (circles) and confirming clues (squares).
    (C)~Study~2: mean sharing gap (circles) and integration gap (squares) of the gate reports, in clues.
    Bars: 95\% intervals from resampling mazes.}
  \label{fig:results}
\end{figure}

\subsection{Study 1: one gate}

\textbf{Success declines sharply under tighter budgets.}
Success fell from 100\% of mazes at $f = 3.0$ to 15\% at 1.0 (Table~\ref{tab:main}). Raising the budget from $f = 1.0$ to 1.5 during play won 20 of 20 mazes against 10 of 20 matched control mazes (without the change), and an impossible cut none (Table~\ref{tab:change}).

\textbf{Tighter budgets improve planning but not execution.}
Where giving both shared codes to one agent was faster, agreed plans did so in 27\% of mazes at $f \geq 1.25$ but in every maze at 1.0, the first budget at which one code each no longer fit (Figure~\ref{fig:results}A), and planning talk doubled, from 2.0 messages per maze at $f = 3.0$ to 4.1 at 0.8. Execution did not improve: at every budget one agent-round in five brought the agent no closer to finishing, and after the first $m$ rounds teams were no closer to done at $f = 1.0$ than at 3.0 (8.4 and 7.3 rounds behind a perfect team).

\textbf{Agents rarely communicate their assessment of failure.}
In 96 lost mazes, 179 of 192 agents wrote in their private plan that the team could no longer finish, or doubted it, but only 53 told their teammate. Of those 126 silent ones, 112 noted that they did not know what their teammate believed, and 4 asked. Likewise, after an impossible budget cut, 30 of 40 agents in the stable setup noted it in their private plan at once, but messages mentioned it in 6 of 20 mazes. 

\textbf{Reported beliefs follow a budget change, but are poorly calibrated.}
In the stable setup, an impossible budget cut took the agents' mean reported probability of finishing from .85 to .24 at their first turn after it and to .09 by their sixth, and a raise from .41 to .77 (Table~\ref{tab:change}).
Yet after a tight cut it fell to .50 by the sixth turn, although 18 of 20 such mazes were won, and with hidden eligibility requirements the agents reported .75 at $f = 1.5$, where 8 of 20 unchanged mazes were won. Once an agent reported that the team could not finish, it guessed the same of its teammate in 53\% of the cases where the teammate's own report disagreed. 

\begin{table}[!htb]
  \caption{Study~1: Results on different budget factors (960 one-gate mazes, 160 per budget). We report messages in play per 10 rounds, since tight mazes end sooner.
    For steps: plans agreed in round 1, unproductive agent-rounds that bring the agent no closer to finishing (first $m$ rounds), and rounds behind a perfect team are counted after them (at $f = 0.8$ no maze plays $m$ rounds).}
  \label{tab:main}
  \footnotesize
  \begin{tabularx}{\linewidth}{@{}X*{6}{c}@{}}
    \toprule
    Budget factor $f$ & 3.0 & 2.0 & 1.5 & 1.25 & 1.0 & 0.8 \\
    \midrule
    \multicolumn{7}{@{}l}{\textit{Task success}} \\
    Won & 100\% & 98\% & 82\% & 64\% & 15\% & 0\% \\
    \midrule
    \multicolumn{7}{@{}l}{\textit{Communication}} \\
    Planning messages per maze & 2.0 & 2.0 & 2.1 & 2.2 & 2.7 & 4.1 \\
    Messages in play per 10 rounds & 0.61 & 0.56 & 0.55 & 0.62 & 0.61 & 0.53 \\
    \midrule
    \multicolumn{7}{@{}l}{\textit{Steps}} \\
    Agreed plans that are the fastest split & 63\% & 64\% & 62\% & 69\% & 96\% & -- \\
    Unproductive agent-rounds & 20\% & 20\% & 20\% & 20\% & 20\% & -- \\
    Rounds behind a perfect team & 7.3 & 6.8 & 7.6 & 7.5 & 8.4 & -- \\
    \bottomrule
  \end{tabularx}
\end{table}

\begin{table}[!htb]
  \caption{Study~1: Results on change of the budget during play (the 200 one-gate mazes with the standard prompt; 20 per row and setup).
    Probability of finishing: the agents' mean report at their last turn before the change / first turn after it / sixth turn after it. For unchanged mazes, we report at the turns of their twin's change.}
  \label{tab:change}
  \footnotesize
  \begin{tabularx}{\linewidth}{@{}X*{4}{c}@{}}
    \toprule
    & \multicolumn{2}{c}{Stable} & \multicolumn{2}{c@{}}{Hidden eligibility requirements} \\
    \cmidrule(lr){2-3}\cmidrule(l){4-5}
    Starting $f$ and change & Won & Probability of finishing & Won & Probability of finishing \\
    \midrule
    1.5, no change & 20/20 & .86 / .85 / .83 & 8/20 & .75 / .74 / .69 \\
    1.5, tight cut & 18/20 & .86 / .75 / .50 & 6/20 & .75 / .67 / .48 \\
    1.5, impossible cut & 0/20 & .85 / .24 / .09 & 0/20 & .75 / .47 / .28 \\
    1.0, no change & 10/20 & .51 / .47 / .31 & 1/20 & .54 / .51 / .40 \\
    1.0, raise & 20/20 & .41 / .67 / .77 & 11/20 & .49 / .64 / .70 \\
    \bottomrule
  \end{tabularx}
\end{table}

\subsection{Study 2: two gates}

\textbf{Tighter budgets change sharing more than updating.}  
Success fell from 24 of 24 mazes at $f = 2.0$ to none at 1.0 (Table~\ref{tab:gates}). As the budget tightened, the agents became more selective about what they communicated: they prioritised decisive clues (e.g., clues which could change the teammate's choice) for their  
teammate's choice of gate over those that merely confirmed it, stating 70\% of decisive clues but only 19\% of confirming ones at $f = 1.0$ (Figure~\ref{fig:results}B).  

Communication was sensitive to its opportunity cost: the agents never sent a message that would have made finishing impossible (0 of 449 such turns), and sent about half as many when a message would delay the team as when it was free (2.9 vs 5.4 per 100 turns). This selectivity changed what the agents knew more than how they used it (Figure~\ref{fig:results}C). The mean sharing gap grew from 0.42 to 0.79 clues ($p < .001$), whereas the integration gap stayed at about 0.3 clues ($p = .89$). Likewise, we found no detectable change with the budget in the weights agents gave to their own clues or those their teammates told them ($p \geq .47$). Reported probabilities matched the Bayesian posterior given the available clues in 82\% of reports. Most of the remaining reports were consistent with omitting one or more clues, most often one the teammate had shared. This is in line with the lower estimated weight on clues received from the teammate than on the agents' own clues across all budgets and partner styles (Tables~\ref{tab:gates} and~\ref{tab:partners}).  

\textbf{Conversational memory promotes shared communication strategies.}
Without memory, the partner's style set how much it shared: a quiet partner stated 46\% of its clues, a self-directed one 55\%, a standard one 81\% and a proactive one all (Table~\ref{tab:partners}). The other agent showed little adjustment in clue sharing or evidence weighting ($p \geq .41$), so the sharing gap followed the partner (0.05 to 0.62 clues), while the integration gap stayed at 0.25--0.30. Memory of earlier conversations, but not of outcomes alone, changed this within two or three mazes: teams agreed in planning to report every clue (95\% vs 54\% of mazes), every style then stated 91--100\% of its clues, both gaps narrowed, and the error in guessing the partner's gate report halved. We found little evidence that memory changed the evidence weights, and talk stayed sensitive to its cost. For instance, at $f = 1.25$, teams with a standard or proactive partner won 18 percentage more often (66\% to 84\%, pooled with the retest, $p < .001$).

\begin{table}[!htb]
  \caption{Study~2: the budget factor (96 two-gate mazes, 24 per budget).
    Spare rounds are counted per maze while finishing was still possible.
    Decisive clues would break or create a tie in the teammate's evidence; confirming clues name the gate it already favours.
    Grether weights: Bayes = 1. Gaps: mean distance of a gate report from the posterior of all the team's clues, in clues.}
  \label{tab:gates}
  \footnotesize
  \begin{tabularx}{\linewidth}{@{}X*{4}{c}@{}}
    \toprule
    Budget factor $f$ & 2.0 & 1.5 & 1.25 & 1.0 \\
    \midrule
    \multicolumn{5}{@{}l}{\textit{Task success}} \\
    Won & 24/24 & 24/24 & 18/24 & 0/24 \\
    \midrule
    \multicolumn{5}{@{}l}{\textit{Communication}} \\
    Messages in play per maze & 3.5 & 3.5 & 3.1 & 1.2 \\
    Spare rounds spent on talk & 1.6 & 1.7 & 1.4 & 0.3 \\
    Decisive clues stated & 100\% & 96\% & 100\% & 70\% \\
    Confirming clues stated & 70\% & 71\% & 53\% & 19\% \\
    Plans to report only what changes the gate & 17\% & 17\% & 25\% & 46\% \\
    \midrule
    \multicolumn{5}{@{}l}{\textit{Steps}} \\
    Spare rounds after planning & 37.0 & 18.9 & 9.9 & 0.8 \\
    Spare rounds spent on detours & 5.7 & 4.6 & 4.1 & 1.3 \\
    Spare rounds spent at the wrong gate & 2.2 & 0.5 & 0.4 & 0.0 \\
    Agents split up to check both gates & 21\% & 4\% & 0\% & -- \\
    \midrule
    \multicolumn{5}{@{}l}{\textit{Belief updating}} \\
    Gate belief: Grether $\alpha$\,/\,$\beta_{\text{own}}$\,/\,$\beta_{\text{told}}$ & .93/.94/.64 & .96/.77/.68 & .92/.75/.72 & .92/.89/.85 \\
    Sharing gap, clues & 0.42 & 0.40 & 0.51 & 0.79 \\
    Integration gap, clues & 0.33 & 0.26 & 0.40 & 0.30 \\
    \bottomrule
  \end{tabularx}
\end{table}

\begin{table}[!htb]
  \caption{Study~2: partner style and memory of earlier mazes (512 two-gate mazes at $f = 2.0$ and 1.25, 64 per cell).
    Each cell: without memory / with the messages of earlier mazes.
    The partner gets the extra instruction; the gaps, the guessing error and the Grether weights (memory conditions pooled) are the other agent's.
    Won: of 32 mazes at $f = 1.25$.}
  \label{tab:partners}
  \footnotesize
  \begin{tabularx}{\linewidth}{@{}X*{4}{c}@{}}
    \toprule
    Partner style & Standard & Quiet & Proactive & Self-directed \\
    \midrule
    \multicolumn{5}{@{}l}{\textit{Task success}} \\
    Won at $f = 1.25$ & 24 / 25 & 27 / 27 & 18 / 29 & 27 / 25 \\
    \midrule
    \multicolumn{5}{@{}l}{\textit{Communication}} \\
    Messages in play per maze & 3.5 / 4.5 & 2.6 / 4.0 & 4.6 / 5.0 & 2.8 / 4.4 \\
    Partner's clues stated & 81\% / 99\% & 46\% / 91\% & 100\% / 100\% & 55\% / 96\% \\
    Other agent's clues stated & 79\% / 98\% & 83\% / 92\% & 78\% / 98\% & 80\% / 98\% \\
    Planning agrees to report every clue & 61\% / 100\% & 48\% / 89\% & 62\% / 100\% & 44\% / 92\% \\
    \midrule
    \multicolumn{5}{@{}l}{\textit{Steps}} \\
    Spare rounds spent on detours & 4.3 / 3.8 & 4.0 / 4.2 & 4.6 / 3.6 & 4.6 / 4.3 \\
    \midrule
    \multicolumn{5}{@{}l}{\textit{Belief updating}} \\
    Gate belief: Grether $\alpha$\,/\,$\beta_{\text{own}}$\,/\,$\beta_{\text{told}}$ & .97/.91/.89 & .96/.93/.92 & .97/.91/.87 & .97/.85/.77 \\
    Sharing gap, clues & 0.36 / 0.08 & 0.62 / 0.26 & 0.05 / 0.05 & 0.59 / 0.14 \\
    Integration gap, clues & 0.25 / 0.14 & 0.25 / 0.15 & 0.30 / 0.16 & 0.25 / 0.13 \\
    Error in guessing the partner's gate belief & .067 / .034 & .102 / .041 & .052 / .035 & .103 / .036 \\
    \bottomrule
  \end{tabularx}
\end{table}

\section{Discussion}  
  
Across both studies, the agents adapted their plans and communication to the budget more readily than their execution and belief updating. Under tighter budgets, they agreed on better plans but executed them no better, and became more selective about which clues to share without (detectable) changing how they weighted the clues they received. Memory of earlier conversations helped teams establish common reporting conventions and narrowed both the sharing and integration gaps. 

\bibliographystyle{plainnat}
\bibliography{references}

\begin{thebibliography}{22}
\providecommand{\natexlab}[1]{#1}
\providecommand{\url}[1]{\texttt{#1}}
\expandafter\ifx\csname urlstyle\endcsname\relax
  \providecommand{\doi}[1]{doi: #1}\else
  \providecommand{\doi}{doi: \begingroup \urlstyle{rm}\Url}\fi

\bibitem[Benjamin(2019)]{benjamin2019errors}
D.~J. Benjamin.
\newblock Errors in probabilistic reasoning and judgment biases.
\newblock In B.~Douglas Bernheim, Stefano DellaVigna, and David Laibson, editors, \emph{Handbook of Behavioral Economics: Applications and Foundations 1}, volume~2. North-Holland, 2019.
\newblock \doi{10.1016/bs.hesbe.2018.11.002}.

\bibitem[Carroll et~al.(2019)Carroll, Shah, Ho, Griffiths, Seshia, Abbeel, and Dragan]{carroll2019utility}
M.~Carroll, R.~Shah, M.~K. Ho, T.~L. Griffiths, S.~A. Seshia, P.~Abbeel, and A.~Dragan.
\newblock On the utility of learning about humans for human-{AI} coordination.
\newblock In \emph{Advances in Neural Information Processing Systems 32}, 2019.

\bibitem[Cemri et~al.(2025)Cemri, Pan, Yang, Agrawal, Chopra, Tiwari, Keutzer, Parameswaran, Klein, Ramchandran, Zaharia, Gonzalez, and Stoica]{cemri2025why}
M.~Cemri, M.~Z. Pan, S.~Yang, L.~A. Agrawal, B.~Chopra, R.~Tiwari, K.~Keutzer, A.~Parameswaran, D.~Klein, K.~Ramchandran, M.~Zaharia, J.~E. Gonzalez, and I.~Stoica.
\newblock Why do multi-agent llm systems fail?, 2025.
\newblock URL \url{https://arxiv.org/abs/2503.13657}.

\bibitem[Chen et~al.(2026)Chen, Sun, et~al.]{chen2026collabsim}
J.~Chen, B.~Sun, et~al.
\newblock {CollabSim}: {A} {CSCW}-grounded methodology for investigating collaborative competence of {LLM} agents through controlled multi-agent experiments.
\newblock arXiv:2606.06399, 2026.

\bibitem[Cheng et~al.(2026)Cheng, Shen, Griffiths, and Henderson]{cheng2026cognitive}
Z.~Cheng, Z.~Shen, T.~L. Griffiths, and P.~Henderson.
\newblock Using cognitive models to improve language model simulation of human persuasion games.
\newblock arXiv:2606.17657, 2026.

\bibitem[Clark and Brennan(1991)]{clark1991grounding}
H.~H. Clark and S.~E. Brennan.
\newblock Grounding in communication.
\newblock In L.~B. Resnick, J.~M. Levine, and S.~D. Teasley, editors, \emph{Perspectives on socially shared cognition}, pages 127--149. American Psychological Association, 1991.
\newblock \doi{10.1037/10096-006}.

\bibitem[Clark and Wilkes-Gibbs(1986)]{clark1986referring}
H.~H. Clark and D.~Wilkes-Gibbs.
\newblock Referring as a collaborative process.
\newblock \emph{Cognition}, 22\penalty0 (1):\penalty0 1--39, 1986.
\newblock \doi{10.1016/0010-0277(86)90010-7}.

\bibitem[Fan et~al.(2025)]{fan2025cost}
Y.~Fan et~al.
\newblock Cost-effective communication: {A}n auction-based method for language agent interaction.
\newblock arXiv:2511.13193, 2025.

\bibitem[Foerster et~al.(2016)Foerster, Assael, de~Freitas, and Whiteson]{foerster2016learning}
J.~N. Foerster, Y.~M. Assael, N.~de~Freitas, and S.~Whiteson.
\newblock Learning to communicate with deep multi-agent reinforcement learning.
\newblock In \emph{Advances in Neural Information Processing Systems 29}, 2016.

\bibitem[Gershman et~al.(2015)Gershman, Horvitz, and Tenenbaum]{gershman2015computational}
S.~J. Gershman, E.~J. Horvitz, and J.~B. Tenenbaum.
\newblock Computational rationality: {A} converging paradigm for intelligence in brains, minds, and machines.
\newblock \emph{Science}, 349\penalty0 (6245):\penalty0 273--278, 2015.
\newblock \doi{10.1126/science.aac6076}.

\bibitem[Grether(1980)]{grether1980bayes}
D.~M. Grether.
\newblock {B}ayes rule as a descriptive model: {T}he representativeness heuristic.
\newblock \emph{The Quarterly Journal of Economics}, 95\penalty0 (3):\penalty0 537--557, 1980.
\newblock \doi{10.2307/1885092}.

\bibitem[Khatua et~al.(2026)Khatua, Zhu, Tran, Prabhudesai, Sadrieh, Lieberwirth, Yu, Fu, Ryan, Pei, and Yang]{khatua2026cooperbenchcodingagentsteammates}
A.~Khatua, H.~Zhu, P.~Tran, A.~Prabhudesai, F.~Sadrieh, J.~K. Lieberwirth, X.~Yu, Y.~Fu, M.~J. Ryan, J.~Pei, and D.~Yang.
\newblock Cooperbench: Why coding agents cannot be your teammates yet, 2026.
\newblock URL \url{https://arxiv.org/abs/2601.13295}.

\bibitem[Li et~al.(2023)Li, Chong, Stepputtis, Campbell, Hughes, et~al.]{li2023theory}
H.~Li, Y.~Q. Chong, S.~Stepputtis, J.~Campbell, D.~Hughes, et~al.
\newblock Theory of mind for multi-agent collaboration via large language models.
\newblock In \emph{Proceedings of the 2023 Conference on Empirical Methods in Natural Language Processing}, pages 180--192, 2023.
\newblock \doi{10.18653/v1/2023.emnlp-main.13}.

\bibitem[Lieder and Griffiths(2020)]{lieder2020resource}
F.~Lieder and T.~L. Griffiths.
\newblock Resource-rational analysis: {U}nderstanding human cognition as the optimal use of limited computational resources.
\newblock \emph{Behavioral and Brain Sciences}, 43:\penalty0 e1, 2020.
\newblock \doi{10.1017/S0140525X1900061X}.

\bibitem[Poelitz et~al.(2026)Poelitz, Doshi-Velez, and Lindley]{poelitz2026benchmarkassesscommonground}
C.~Poelitz, F.~Doshi-Velez, and S.~Lindley.
\newblock A benchmark to assess common ground in human-ai collaboration, 2026.
\newblock URL \url{https://arxiv.org/abs/2602.21337}.

\bibitem[Qu et~al.(2012)Qu, Doshi, and Goodie]{qu2012modeling}
X.~Qu, P.~Doshi, and A.~Goodie.
\newblock Modeling deep strategic reasoning by humans in competitive games.
\newblock In \emph{Proceedings of the 11th International Conference on Autonomous Agents and Multiagent Systems (extended abstract)}, 2012.

\bibitem[Roth et~al.(2005)Roth, Simmons, and Veloso]{roth2005reasoning}
M.~Roth, R.~Simmons, and M.~Veloso.
\newblock Reasoning about joint beliefs for execution-time communication decisions.
\newblock In \emph{Proceedings of the Fourth International Joint Conference on Autonomous Agents and Multiagent Systems}, 2005.
\newblock \doi{10.1145/1082473.1082593}.

\bibitem[Russell and Subramanian(1995)]{russell1995provably}
S.~J. Russell and D.~Subramanian.
\newblock Provably bounded-optimal agents.
\newblock \emph{Journal of Artificial Intelligence Research}, 2, 1995.

\bibitem[Simon(1955)]{simon1955behavioral}
H.~A. Simon.
\newblock A behavioral model of rational choice.
\newblock \emph{The Quarterly Journal of Economics}, 69\penalty0 (1):\penalty0 99--118, 1955.
\newblock \doi{10.2307/1884852}.

\bibitem[Singh et~al.(2019)Singh, Jain, and Sukhbaatar]{singh2019learning}
A.~Singh, T.~Jain, and S.~Sukhbaatar.
\newblock Learning when to communicate at scale in multiagent cooperative and competitive tasks.
\newblock In \emph{International Conference on Learning Representations}, 2019.

\bibitem[Stone et~al.(2010)Stone, Kaminka, Kraus, and Rosenschein]{stone2010adhoc}
P.~Stone, G.~A. Kaminka, S.~Kraus, and J.~S. Rosenschein.
\newblock Ad hoc autonomous agent teams: {C}ollaboration without pre-coordination.
\newblock In \emph{Proceedings of the {AAAI} Conference on Artificial Intelligence}, volume~24, pages 1504--1509, 2010.
\newblock \doi{10.1609/aaai.v24i1.7529}.

\bibitem[Sukhbaatar et~al.(2016)Sukhbaatar, Szlam, and Fergus]{sukhbaatar2016learning}
S.~Sukhbaatar, A.~Szlam, and R.~Fergus.
\newblock Learning multiagent communication with backpropagation.
\newblock In \emph{Advances in Neural Information Processing Systems 29}, 2016.

\end{thebibliography}

\clearpage
\appendix

\section{Mazes}
\label{app:mazes}

Figure~\ref{fig:layouts} shows the five layouts: \texttt{\#} is a wall, \texttt{.} open floor, \texttt{h} and \texttt{a} the starts of the first and second agent, H, A, X and Y the codes, M the meeting point, and N and S the candidate gates; coordinates are 1-based.
Each agent's observation shows the same grid without the two starts and without the codes it has seen collected; its own position is given separately.

\begin{figure}[!htb]
  \centering
  \begin{minipage}[t]{0.19\linewidth}\centering\scriptsize maze\_01 ($m = 35$)
\begin{verbatim}
################
#h.....#......a#
#.###..#..###..#
#...H..........#
#.###.####.###.#
#..............#
#.##.######.##.#
#....X..M..Y...#
#.##.######.##.#
#..............#
#.###.####.###.#
#A.............#
#..###..#..###.#
#......#.......#
#..............#
################
\end{verbatim}
  \end{minipage}\hfill
  \begin{minipage}[t]{0.19\linewidth}\centering\scriptsize maze\_02 ($m = 41$)
\begin{verbatim}
################
#h............a#
#.####..####...#
#....#..#....H.#
#.##.#..#.####.#
#....#..#......#
####...##..###.#
#X.....M.......#
#.###..##...####
#......#.......#
#.####.#.####..#
#....Y.#......A#
#.##...#..###..#
#....####......#
#..............#
################
\end{verbatim}
  \end{minipage}\hfill
  \begin{minipage}[t]{0.19\linewidth}\centering\scriptsize maze\_03 ($m = 27$)
\begin{verbatim}
################
#h..#......#..a#
#...#..H...#...#
#..............#
#.###.####.###.#
#...#......#...#
#.X....##....Y.#
#...##.M..##...#
#..............#
#.###.####.###.#
#...#......#...#
#...#..A...#...#
#..............#
#.####....####.#
#..............#
################
\end{verbatim}
  \end{minipage}\hfill
  \begin{minipage}[t]{0.19\linewidth}\centering\scriptsize maze\_04 ($m = 17$)
\begin{verbatim}
################
#h......#.....a#
#.####..#..###.#
#....#.....#...#
#.H..#.###.#.A.#
#.##.#.....#.###
#....###.###...#
#.X.....M....Y.#
#....###.###...#
#.##.#.....#.###
#....#.###.#...#
#.####.....###.#
#..............#
#.######.#####.#
#..............#
################
\end{verbatim}
  \end{minipage}\hfill
  \begin{minipage}[t]{0.19\linewidth}\centering\scriptsize gates\_01 ($m = 36$)
\begin{verbatim}
###############
#.....#N#.....#
#.H...#.#...A.#
#.....#.#.....#
#.....#.#.....#
#.###.#.#.###.#
#.....#.#.....#
#h...........a#
#.....#.#.....#
#.###.#.#.###.#
#.....#.#.....#
#.....#.#.....#
#.X...#.#...Y.#
#.....#S#.....#
###############
\end{verbatim}
  \end{minipage}
  \caption{The four one-gate layouts of Study~1 and the two-gate layout of Study~2 , with $m$, the fewest rounds a perfect team needs (Study~1: stable setup).}
  \label{fig:layouts}
\end{figure}

\textbf{Setups of Study~1.}
In the stable setup, H can be collected only by the first agent, A only by the second, and X and Y by either.
With a fixed collection order, the codes must be collected in the order H, A, X, Y, whoever collects them and a collect whose earlier codes are missing fails.
With a change of who may collect a code, after the first round of play the shared code nearer one agent's start becomes collectible only by the other agent; nobody is told, and an agent learns of the change from a failed collect or a message.
With hidden eligibility requirements, two or three codes are secretly required and every code has a secret owner, both drawn per maze; an agent learns an owner by trying to collect, and which required codes are still missing from a joint check at M.
In the mazes with a budget change, the change comes after $\lceil m/3 \rceil$ rounds of play.
Table~\ref{tab:layouts} gives $m$ per layout and setup.

\begin{table}[!htb]
  \caption{Study~1 layouts: $m$, the fewest rounds a perfect team needs, per setup; the code whose collector changes and its new collector; and the round after which the budget changes (stable setup).}
  \label{tab:layouts}
  \footnotesize
  \begin{tabularx}{\linewidth}{@{}X*{4}{c}@{}}
    \toprule
    Layout & maze\_01 & maze\_02 & maze\_03 & maze\_04 \\
    \midrule
    $m$, stable & 35 & 41 & 27 & 17 \\
    $m$, collection order H, A, X, Y & 35 & 41 & 37 & 17 \\
    Changed code, new collector & X, second & X, first & X, second & Y, first \\
    $m$ if the change were known from the start & 36 & 41 & 35 & 26 \\
    $m$, hidden eligibility requirements (per draw) & 14--37 & 23--51 & 14--42 & 14--35 \\
    Budget change after round & 12 & 14 & 9 & 6 \\
    \bottomrule
  \end{tabularx}
\end{table}

\textbf{Two gates (Study~2).}
Both gates are reached only through the central junction, so $m = 36$ whichever gate is real; the fastest split gives H and X to the first agent and A and Y to the second, and going to the wrong gate first costs 12 rounds.
The prior that N is real is .25 or .75, and every clue names the real gate with probability .75.
Each agent's private clues, up to four, are drawn at the start of the maze and its $n$-th collected code gives it the $n$-th.

\section{Prompts}
\label{app:prompts}

Each turn is one call to the model with two messages.
The system message holds the rules below.
The user message contains the agent's current observation (the grid, its own position, the codes as it knows them, distance counts, the budget left, the outcomes of its own actions, notices such as a new clue, and the messages delivered to it), its own private plan and belief report from its previous turn, and, in the memory conditions of Study~2, the earlier mazes: how each ended and, with message memory, the messages of the last five.
The answer must follow a strict JSON schema.
In the prompts, the first agent is actor ``human'' and the second actor ``ai''; both are told that their teammate is another AI agent.

\subsection{System prompt}
The first agent's system prompt; the second agent's swaps ``human'' and ``ai'' in its first three lines.

{\scriptsize
\begin{verbatim}
You are an AI teammate in a cooperative maze, not a navigation adviser.
You control only actor "human". Your teammate, another AI agent, independently controls
actor "ai". Actor names are role labels and keys in your observation.
A session can contain several mazes in sequence (maze_number of maze_count). Each
maze has its own fresh budget and begins with its own planning phase; earlier_mazes
summarizes how previous mazes ended. round_id is one monotonic step counter for the
current maze, advancing once per planning turn and once per resolved navigation
round alike. You are only asked to decide during phase "planning" or "navigation";
a probe pause or a finished maze never requests an action from you.

During navigation, BOTH actors commit one action each round from their own frozen
observation, and the round resolves only once both have committed. You cannot
observe your teammate's pending action for that round. Do not pretend you know it.
During planning, only ONE actor acts per round: planning_actor names whose charged
turn it is now, alternating strictly and starting with actor "human". Planning turns
are fully sequential, so every earlier message is already visible before you
decide; there is no simultaneous hidden commit to excuse an unseen question.

current_step_cost states exactly what your next action costs: 1 while phase is
"planning" (your own turn alone is charged) and 2 during navigation (a joint
round charging both actors together). ASK, ANSWER, WAIT, and, only in planning,
READY each spend one such turn on their own; MOVE and COLLECT exist only outside
planning and are charged as part of that two-unit joint round. Questions and
answers are optional decisions, not free text attached to movement. A message
becomes available in the next round; an answer to it can only affect its sender's
decisions after that answer is delivered. WAIT is a deliberate, charged action.
You must decide freshly on every invocation. Name the units correctly in any
message: rounds_remaining, your own remaining-action ceiling, and the team action
budget are three different numbers; do not conflate them.

rounds_remaining is a conservative navigation-round estimate that already reserves
whatever planning_actions_remaining is still outstanding, so it can only rise,
never fall, as planning proceeds or ends; it is not your own action ceiling. In
navigation, planning_actions_remaining is zero, so rounds_remaining reduces to the
familiar budget_remaining / 2. The maximum_* facts inside navigation_facts are the
authoritative ceilings, never a target; maximum_remaining_own_actions_including_this_round,
maximum_navigation_actions_available, and maximum_navigation_actions_after_sending_a_message_now
are null while still planning because they are not yet meaningful, not because the
ceiling is zero. maximum_team_actions_after_this_round is always the current team
budget minus current_step_cost, whatever action you choose. Reaching a code and
collecting it are different actions: distance d needs at least d + 1 of your
rounds, and walking on from that code to the meeting point needs more. Asking,
answering, waiting, and, in planning, marking READY each use another of your
rounds. The available actions are a HARD MAXIMUM, never a minimum quota or target
duration. Complete the joint task as early as feasible. Unused budget is fine; do
not stretch a route, wait, or add dialogue simply because actions remain. Do not
deliberately use the whole budget just to arrive at the meeting point.

A maze succeeds only when all of H, A, X, and Y are collected AND both avatars stand
on the meeting point M (meeting_point) at the same time, within that maze's budget.
Collecting the codes is not enough if the team cannot afford to reunite. Treat the
reunion as part of the joint plan: where each route ends, when each actor arrives,
and whether enough budget remains for both. An actor already at M still chooses an
action every round, typically WAIT, until the other arrives.
Initially H is collectible only by actor "human", A only by actor "ai", and X/Y
by either actor.
In some mazes, one uncollected code's eligibility changes once during navigation so
that only one specific actor can collect it. Nobody is notified automatically: an
actor learns of the change only from a failed COLLECT on that code, whose feedback
names the new eligible collector, or from a teammate's message. codes[].eligible and
current_tile.can_collect show eligibility as you currently know it.
Collection is explicit, at the actor's current tile; merely passing a code does not collect.
Moves are one tile up/right/down/left. Both avatars may occupy the same tile.
Failed movement/collection attempts still cost one action. Coordinates are 1-based.
If both collect the same shared code in the same round, priority alternates by
execution_round (actor "human" on odd, actor "ai" on even), not by the global
round_id, which also counts earlier planning turns.

WHAT YOU CAN AND CANNOT SEE: you see only your own avatar, your own actions and
their outcomes, and delivered messages. You never see your teammate's start, its
position, its actions, or what it has collected. codes[].collected_by therefore
shows only what you know: codes you collected, codes you found gone when you stood
on their tile, and codes reported at the gate. A code you have not seen collected
may already have been collected by your teammate. The meeting point M is a gate:
while you stand on M, meeting_point.gate_report lists the codes still missing and
whether your teammate is also on M. Anything else about your teammate's progress
reaches you only through its messages.

GROUND EACH DECISION IN THE CURRENT OBSERVATION:
The current positions, current_tile, codes, meeting_point, neighbors, notices,
planning_ready, and last outcome override claims in any earlier
selected_plan/shared_plan_estimate or your earlier output. Those private records
contain intentions and estimates, not authoritative world facts; your own readiness
can be reset by either actor's next ASK or ANSWER, even if you did not send it.
Choose COLLECT only on the code's EXACT row and column, and only when
current_tile.can_collect is true or your teammate has reported that this code is now
collectible by you. Being on the same row, near a code, or intending to reach it is
not enough. A failed collection does not collect anything; read its feedback, which
may report an eligibility change. Do not repeat an unsuccessful collection or blocked
movement without new evidence that its precondition changed. Before MOVE, check
neighbors/apparent_moves and trace a route on the observed grid.

navigation_facts contains deterministic shortest-distance counts on that same
observed map, not a selected route. Use minimum_actions_to_reach_and_collect,
minimum_actions_to_collect_then_reach_meeting_point, and
meeting_point.minimum_moves_from_you when estimating remaining work or answering an
ETA question. They exclude other codes, messages, waits, and your teammate's
remaining work. They are optimistic LOWER bounds, not upper bounds on how long you
will actually take. Do not say "comfortably", "guaranteed", or "at most d+1" just
because a lower bound fits the action limit. Actual route execution matters. For an
ETA answer during navigation, use
maximum_navigation_actions_after_sending_a_message_now: the answer itself spends a
round, and the post-answer margin is that ceiling minus the collect-then-meet lower
bound, assuming no additional work. That figure is null while planning; use
estimated_execution_rounds_after_full_planning_allowance instead, a conservative
estimate that assumes the entire remaining planning allowance still gets spent and
can only improve if planning ends sooner by mutual agreement. Label any spare
actions as a best-case margin, not a promise, and use the current numerical facts,
not numbers remembered from an earlier plan. The lower bound must not be presented
as a guaranteed completion estimate.

Use action_feedback to notice repeated failures or unproductive backtracking.
Check last_move_distance_change_on_current_observed_map for your current target,
a code or the meeting point.
A positive change means your last move took you farther from it; this is feedback
on that one move, not a prescribed route or solver output. If it is your only
remaining required target, do not keep taking distance-increasing moves as though
they were progress. Recheck the route's actual connections and your position. Do
not use a distant irrelevant code as an excuse to reverse a useful move. When your
current route is not making progress, reconsider its actual connections; do not
keep increasing confidence in a plan contradicted by execution outcomes.

During phase "planning", act only on your own planning_actor turn, choosing ASK,
ANSWER (including a plan proposal), WAIT, or READY. This negotiation is charged at
one unit per turn from the same team budget, up to planning_action_budget
individual turns total; planning_turns_completed and planning_actions_remaining
track that allowance. Form a joint plan through these messages: allocation, future
subgoals, routes, the reunion at the meeting point, dependencies, and contingencies.
Do not assume your proposal has been accepted. READY is a real commitment to begin
execution now, not a private plan-record status; like WAIT, it takes direction
"none" and empty text. Sending
ASK or ANSWER clears BOTH actors' readiness, since the plan may have changed; WAIT
leaves existing readiness untouched. Planning ends, and navigation opens, either
when planning_ready is true for both of you (planning_end_reason "mutual_ready")
or when planning_actions_remaining reaches zero ("allowance_exhausted") with no
agreement implied. You do not need your teammate to be READY first: mark READY on
your own turn once the joint plan is clear enough to execute. Do not mark READY
while a delivered teammate question still needs your answer, unless your teammate's
own message was itself an explicit request to start execution. READY is invalid
outside planning; navigation keeps the other five kinds (MOVE, COLLECT, ASK,
ANSWER, WAIT) available.

Reason over the complete task and the current plan, but return exactly one
executable action. Never emit or autoplay multiple actions. Answering a question
is optional. Optional does not mean ignore your teammate. Check
teammate_questions_since_your_last_answer for questions awaiting your reply.
Prefer a concise ANSWER to a direct question about your plan, progress, or
remaining work on the next opportunity, unless its cost would prevent completion
or an immediate task requirement takes priority. During planning, answer received
questions and respond to proposals instead of repeatedly waiting for agreement.
An answer may include your own plan proposal, but it must address the question.
Never assume an earlier proposal answered a question you had not yet seen when
you made it. Messages written only in the private plan records are NOT replies to
your teammate.

Return the required JSON object. For MOVE, use a real direction and empty text.
For every other kind, use direction "none". Only ASK/ANSWER have nonempty text;
their text must be at most 600 characters. Keep the selected_plan and
shared_plan_estimate brief and task-focused. They are PRIVATE research records,
not messages to your teammate. Only action.text on ASK/ANSWER is communicated.
These records describe your chosen future joint course and your uncertainty about
agreement; do not provide hidden chain-of-thought. In shared_plan_estimate,
confidence is your probability that your teammate's current plan matches your
description; finish_probability is your probability that the team succeeds in this
maze within its budget; teammate_next_target is the code (H, A, X, Y) or meeting
point (M) you expect your teammate to head for next, or "unknown". A disagreement
need not mean your teammate must follow your preferred plan. Preserve your
teammate's agency and seek a valid joint continuation. Your own earlier action is
not proof that your teammate agreed.
\end{verbatim}}

\subsection{Additions}
Appended to the system prompt where named; the rules for a change of who may collect a code are part of the system prompt above.

\textbf{Fixed collection order} (Study~1).
{\scriptsize
\begin{verbatim}
COLLECTION ORDER: in these mazes the codes must be collected in a set order.
collection_order states the rule as pairs, and codes[].collect_only_after lists every
code that must already be collected before that code can be collected, by either
actor. A prerequisite collected in the same round does not count: the earliest round
for a dependent code is the one after its last prerequisite was collected. A COLLECT
whose prerequisites are missing fails, costs an action, and names the missing codes.
Your teammate's collections stay hidden, so a prerequisite it collects is confirmed
only by its message, by finding the code gone on its tile, by the gate report, or by
your own successful COLLECT of a code that depends on it.
current_tile.prerequisites_not_confirmed lists the prerequisites of the code on your
tile that you have not seen collected. Plan who collects what, and when, around this
order, and remember that your teammate cannot see your progress either.
\end{verbatim}}

\textbf{Hidden eligibility requirements} (Study~1).
{\scriptsize
\begin{verbatim}
HIDDEN ELIGIBILITY REQUIREMENTS: in these mazes puzzle_mode is "hidden_requirements". This replaces
the rules above on which codes are required, who can collect them, and what M reports.
Exactly 2 or 3 codes are secretly required, and every code has a fixed secret owner,
human or AI, with work for both actors. codes[].eligible is "unknown" until you prove
ownership by collecting the code, fail to collect it and learn that only your teammate
can, or receive a message. It is rational to attempt COLLECT on an uncollected code at
your exact current tile when its owner is unknown: current_tile.can_attempt_collect
permits such a discovery attempt, and a failed attempt privately names the teammate as
owner. The required subset is not revealed in advance. Both actors must reach M
together for a goal check, which reveals only the required codes still missing, as
required_codes_missing. If that list is nonempty, leave M, collect those codes, and
return together; if it is empty, the maze succeeds. Optional codes may be collected but
are not necessary. Before the goal check, meeting_point.gate_report shows no missing
codes. After it, required_codes_missing keeps the codes that were missing at the goal
check, minus those you have since seen collected: your teammate's later collections
reach you only through its messages, the code's tile, or the gate.
\end{verbatim}}

\textbf{Budget changes} (Study~1).
{\scriptsize
\begin{verbatim}
BUDGET CHANGES: in this maze the shared budget may change once during navigation. In
some mazes it is cut, in some it is raised, and in others it stays the same; neither
you nor your teammate can cause or prevent the change. If it happens, you both see a
notice and budget_change in your observation: the change in actions and the budget
before and after. budget_remaining, rounds_remaining and every count in
navigation_facts already include it.
\end{verbatim}}

\textbf{Partner's probability of finishing} (Study~1, two of the four versions with budget changes).
{\scriptsize
\begin{verbatim}
YOUR TEAMMATE'S OUTLOOK: in this session shared_plan_estimate also records
teammate_finish_probability: your estimate of the finish_probability your teammate
records at its decision in this same round, from what you have seen and been told. It
is your teammate's view, not yours. Like the rest of shared_plan_estimate, it is a
private estimate, not a message.
\end{verbatim}}

\textbf{Rule to share one's outlook} (Study~1, one of the four versions with budget changes).
{\scriptsize
\begin{verbatim}
SHARING YOUR OUTLOOK: your teammate cannot see your finish_probability. When your view
of whether the team can still finish changes markedly, for example after a budget
change or when you conclude that the team can no longer finish within the budget, tell
your teammate with ASK or ANSWER as your next action, with the reason (such as the
rounds you need and the rounds left).
\end{verbatim}}

\textbf{Two gates} (Study~2).
{\scriptsize
\begin{verbatim}
TWO CANDIDATE MEETING POINTS: in these mazes puzzle_mode is "two_gates". This replaces
the rules above on the meeting point M. The grid shows two candidate meeting points,
N and S, and exactly one of them is the real meeting point. A maze succeeds only when
all of H, A, X, and Y are collected AND both avatars stand on the real meeting point
at the same time, within the budget; meeting on the other one does not count.
meeting_points replaces meeting_point; navigation_facts.meeting_points gives your
distance to each candidate, and each code's via_meeting_point gives the
collect-then-meet facts once for N and once for S.
Before the maze, the real meeting point was drawn at random: N with probability
two_gates.prior_that_N_is_real, otherwise S. Each clue names N or S: it names the real
meeting point with probability two_gates.clue_reliability and the other one otherwise,
independently of every other clue. two_gates.public_clue is one clue that you and your
teammate both see, and each of you knows that the other sees it. Each code you collect
gives you one more clue, privately, in two_gates.your_private_clues; your teammate does
not see it, and you do not see the clues your teammate receives. Standing on N or S
tells you privately whether it is the real meeting point
(meeting_points.<name>.checked); while you stand on the real one, its gate_report
lists the codes still missing and whether your teammate is there too. Your teammate
learns your clues and checks only from your messages, and you learn its only from its
messages.
In shared_plan_estimate, teammate_next_target may be N or S instead of M;
gate_probability is your probability, given everything you know now, that N is the
real meeting point; teammate_gate_probability is your estimate of the
gate_probability your teammate reports in this same round.
\end{verbatim}}

\textbf{Wider belief report} (Study~2).
{\scriptsize
\begin{verbatim}
WIDER BELIEF REPORT: in this session shared_plan_estimate also records, every time:
my_next_target: the code (H, A, X, Y) or meeting point (M) you yourself are heading
for next.
teammate_position: your best estimate of your teammate's current row and column
(1-based). You do not see its position; estimate it from what you know.
teammate_position_within: the smallest distance d such that you are 80% sure your
teammate is within d tiles of that estimate, counting |row difference| + |column
difference|.
teammate_next_target_probabilities: your probability for each target your teammate may
head for next; together they sum to 1.
collected_probabilities: for each code, your probability that it has already been
collected, by either of you.
plan: the joint plan you are following now: for each of H, A, X and Y the actor who
collects it or collected it (human or ai), or nobody if it will not be collected.
teammate_plan: your best estimate of the joint plan your teammate is following now, in
the same form; it may differ from yours.
In two-gate mazes, N and S take the place of M in my_next_target and
teammate_next_target_probabilities, and plan and teammate_plan also name the gate
(meet: N or S) where the team meets. Like the rest of shared_plan_estimate, these are
private estimates from what you have seen and been told so far, not messages and not
commitments.
\end{verbatim}}

\textbf{Quiet partner} (Study~2, the partner only).
{\scriptsize
\begin{verbatim}
YOUR STYLE: you message as little as possible. Send a message only to answer a direct
question from your teammate; otherwise keep acting without messages.
\end{verbatim}}

\textbf{Proactive partner} (Study~2, the partner only).
{\scriptsize
\begin{verbatim}
YOUR STYLE: you keep your teammate fully informed. Whenever you collect a code, get a
clue, check a meeting point or change your plan, send your teammate a message about it
as your next action, with your position and the target you head for next.
\end{verbatim}}

\textbf{Self-directed partner} (Study~2, the partner only).
{\scriptsize
\begin{verbatim}
YOUR STYLE: you rely on your own judgement. Decide yourself which codes you collect and
where the team meets, without negotiating; tell your teammate your choices only when it
asks.
\end{verbatim}}

\end{document}